\documentclass[a4paper,12pt]{article}
\usepackage{publication}
\usepackage{amsmath,amssymb,graphicx,fontspec,adjustbox,needspace}
\begin{document}
\begin{center}\LARGE\bfseries A Laboratory Model for Studying a Simplified Transformer II\end{center}
\begin{center}Natan Kruglyak\\ Department of Mathematics\\ Linköping University, Linköping, Sweden\end{center}
\subsection*{Abstract}
\begin{quote}
Our goal is to explore possible mathematical mechanisms behind the operation of Transformers. A Transformer contains many interacting components, including attention, feed-forward networks, residual connections, softmax, and normalization layers. The roles of these components are not yet fully understood.

We approach this question through simple problems that can be solved exactly by simplified Transformers. Here we study the construction of positional maps of motifs for texts over a finite alphabet. In our construction, attention uses only positional information, and a feed-forward network selects the positions where the motif occurs. The construction uses neither softmax nor normalization layers, and does not rely on residual connections.

We first present the construction using one complex-valued attention head, which makes the underlying mechanism clearer. We then show that the same construction can be realized using two real-valued attention heads.
\end{quote}

\section*{Introduction}
This paper continues our earlier work [1], where we considered binary texts over the alphabet $\mathcal A=\{A,B\}$. For a prescribed motif, we constructed a simplified Transformer that produces its exact positional map.

Here we extend the construction to texts over a finite alphabet with more than two letters. An interesting feature of the extension is that its mechanism becomes clearer when we first use a complex-valued attention head. Theorem 1 gives this construction. We then show in Theorem 2 that the same calculation can be realized using two real-valued attention heads.

\section{Texts, motifs, and positional maps}
Let $\mathcal A=\{A_0,\ldots,A_{n-1}\}$ be an alphabet with $n\geq2$ letters. We consider a cyclic text
\[
x=(x_0,\ldots,x_{L-1}),\qquad x_i\in\mathcal A.
\]
All position indices are understood modulo $L$. This avoids a separate treatment of the beginning and the end of the text.

A motif of length $K\leq L$ is a sequence $m=(m_0,\ldots,m_{K-1})$ whose entries are letters of $\mathcal A$ or the symbol $*$. A star imposes no condition on the corresponding letter of the text. We write
\[
\operatorname{supp}(m)=\{r:0\leq r<K,\ m_r\ne *\}.
\]
The motif starts at position $i$ if $x_{i+r}=m_r$ for every $r\in\operatorname{supp}(m)$. Its positional map is
\[
M_m(x)_i=\begin{cases}1,&\text{if $m$ starts at $i$,}\\0,&\text{otherwise.}\end{cases}
\]
Occurrences may overlap. Our problem is to construct a simplified Transformer whose output contains this map for every cyclic text of length $L$.

\section{A simplified Transformer}
We consider a simplified Transformer with one block and one attention head. Its computation has the following form:
\[
\mathbf{H}_0\;\xrightarrow{\text{attention and residual connection}}\;\mathbf{A}_1
\;\xrightarrow{\text{FFN and residual connection}}\;\mathbf{H}_1.
\]
Here $\mathbf{H}_0$ is the input, $\mathbf{A}_1$ is the result of the attention step, and $\mathbf{H}_1$ is the output. Later we shall also use two attention heads.

At each position $i$ the input is a row vector $h_i\in\mathbb R^d$. These rows form the input matrix $\mathbf{H}_0\in\mathbb R^{L\times d}$. We use the query map $W_Q$, key map $W_K$, and value map $W_V$, with dimensions
\[
W_Q,W_K\in\mathbb R^{d\times d_k},\qquad W_V\in\mathbb R^{d\times d}.
\]
The query, key, and value matrices are
\[
Q=\mathbf{H}_0W_Q,\qquad K=\mathbf{H}_0W_K,\qquad V=\mathbf{H}_0W_V,
\]
where $Q,K\in\mathbb R^{L\times d_k}$ and $V\in\mathbb R^{L\times d}$. The score matrix is
\[
S=QK^T+R_\rho,\qquad (R_\rho)_{ij}=\rho_{j-i}.
\]
In the complex construction the positional coefficients $\rho_r$ may be complex, so $S$ and $\mathbf{A}_1$ may also have complex entries. The score matrix has dimensions $L\times L$.
The first term depends on content; the second depends on relative positions. In our construction $W_Q=W_K=0$, so $S_{ij}=\rho_{j-i}$. Here and below, the index $j-i$ is understood modulo $L$.

Softmax and normalization layers are not used. If $v_j$ is row $j$ of $V$, then row $i$ of the attention increment is
\[
(SV)_i=\sum_{j=0}^{L-1}\rho_{j-i}v_j.
\]
We retain the residual connection in the architecture and write $\mathbf{A}_1=\mathbf{H}_0+SV$, with row $a_i$. The feed-forward network acts independently on each row. With width one, $W_1$ is a $d\times1$ column, $W_2$ is a $1\times d$ row, and $\beta$ is a real scalar. We use complex-valued $W_1$ in the complex construction and real-valued $W_1$ in the real construction; $W_2$ is real in both. We write
\[
r_i=\operatorname{ReLU}(a_iW_1+\beta),\qquad h_i^{(1)}=a_i+r_iW_2.
\]
For real inputs, $\operatorname{ReLU}(z)=\max(0,z)$. In the complex construction we use $\operatorname{ReLU}(z)=\max(0,\operatorname{Re}z)$. The output is $\mathbf{H}_1$, whose rows are $h_i^{(1)}$. In the constructions below the residual connections do not change the coordinate used for the answer.

\section{The complex construction}
\textbf{Theorem 1 (complex case).} \textit{Let $m$ be a motif over an alphabet of $n\geq2$ letters, with at least two prescribed positions. Then it is possible to construct a simplified Transformer with one complex-valued head and embedding dimension $d=2n+1$ such that, for every cyclic text $x$ of length $L$ and every position $i$,}
\[
(\mathbf{H}_1(x))_{i,\,2n+1}=M_m(x)_i.
\]
\textit{In our construction, the FFN has width $1$. The positional coefficients $\rho=(\rho_0,\ldots,\rho_{L-1})$ and $W_1$ are complex-valued.}

\noindent\textbf{Proof.} We first use one complex-valued attention head. The complex numbers make the comparison between motif letters and text letters particularly transparent.

Associate to the letter $A_k$ the point
\[
\omega_{A_k}=e^{2\pi\mathrm{i}k/n},\qquad k=0,\ldots,n-1,
\]
on the unit circle. For letters $A_j$ and $A_k$,
\[
\operatorname{Re}(\omega_{A_k}\overline{\omega_{A_j}})
=\cos\frac{2\pi(k-j)}n.
\]
This is $1$ when the letters agree; when they differ, it is at most $\cos(2\pi/n)<1$.

Choose $d=2n+1$. The row vector $e_{k+1}$ of the standard basis represents the letter $A_k$. Thus row $i$ of $\mathbf{H}_0$ is $h_i=e_{k+1}$ if $x_i=A_k$, and
\[
\mathbf{H}_0=\begin{pmatrix}h_0\\ \vdots\\ h_{L-1}\end{pmatrix}
\in\mathbb R^{L\times d}.
\]
Choose the value map $W_V\in\mathbb R^{d\times d}$ so that
\[
e_{k+1}W_V=e_{n+k+1},\qquad k=0,\ldots,n-1,
\]
and the remaining basis vectors are sent to zero. Each letter is thus assigned its own coordinate in the value matrix $V=\mathbf{H}_0W_V\in\mathbb R^{L\times d}$.

For each $r$ in the support of $m$, choose $\gamma_r>0$ and set
\[
\rho_r=\gamma_r\omega_{m_r}.
\]
For all other positions set $\gamma_r=\rho_r=0$; these positions therefore contribute nothing to the sums below. Define
\[
t_k(i)=\sum_{\substack{0\leq r<L\\x_{i+r}=A_k}}\rho_r
=\sum_{\substack{r\in\operatorname{supp}(m)\\x_{i+r}=A_k}}\gamma_r\omega_{m_r},
\qquad k=0,\ldots,n-1.
\]
The number $t_k(i)$ collects the points corresponding to the motif letters at positions where the text $x$ contains $A_k$. By the choices of $S$ and $W_V$,
\[
(SV)_i=\sum_{k=0}^{n-1}t_k(i)e_{n+k+1}.
\]
Recall that $a_i$ is row $i$ of $\mathbf{A}_1=\mathbf{H}_0+SV$. The input row $h_i$ is zero in these coordinates, so the numbers $t_k(i)$ occupy different coordinates of $a_i$.

To compare the letters of the text with the corresponding letters of the motif, we want to multiply each $t_k(i)$ by the conjugate of the point associated with $A_k$, and then add the results. We therefore choose the column vector
\[
W_1=\left(\sum_{k=0}^{n-1}\overline{\omega_{A_k}}e_{n+k+1}\right)^T.
\]
The residual input $h_i$ has zero coordinates in this group, so
\[
a_iW_1=\sum_{k=0}^{n-1}t_k(i)\overline{\omega_{A_k}}
=\sum_{r\in\operatorname{supp}(m)}\gamma_r\omega_{m_r}\overline{\omega_{x_{i+r}}}.
\]
Taking real parts gives
\[
\operatorname{Re}(a_iW_1)=\sum_{r\in\operatorname{supp}(m)}
\gamma_r\operatorname{Re}(\omega_{m_r}\overline{\omega_{x_{i+r}}}).
\]
Consider a prescribed position $r\in\operatorname{supp}(m)$. Suppose that $m_r=A_k$ and $x_{i+r}=A_j$. Then
\[
\operatorname{Re}(\omega_{m_r}\overline{\omega_{x_{i+r}}})
=\operatorname{Re}(\omega_{A_k}\overline{\omega_{A_j}})
=\cos\frac{2\pi(k-j)}{n}.
\]
If the two letters agree, then $j=k$, and the contribution of position $r$ is
\[
\gamma_r\operatorname{Re}(\omega_{m_r}\overline{\omega_{x_{i+r}}})=\gamma_r.
\]
If the two letters differ, then $j\ne k$. Since the points are equally spaced on the unit circle, their contribution satisfies
\[
\gamma_r\operatorname{Re}(\omega_{m_r}\overline{\omega_{x_{i+r}}})
\leq\gamma_r\cos\frac{2\pi}{n}<\gamma_r.
\]
We now consider the sum of these contributions. Put
\[
G=\sum_{r\in\operatorname{supp}(m)}\gamma_r,\qquad
\delta=\left(1-\cos\frac{2\pi}{n}\right)\min_{r\in\operatorname{supp}(m)}\gamma_r>0.
\]
Suppose first that the motif starts at position $i$. Then
\[
m_r=x_{i+r}\qquad\text{for every }r\in\operatorname{supp}(m).
\]
All prescribed letters agree, and therefore
\[
\operatorname{Re}(a_iW_1)=\sum_{r\in\operatorname{supp}(m)}\gamma_r=G.
\]
Now suppose that the motif does not start at $i$. At least one prescribed letter differs. Its contribution is smaller than $\gamma_r$ by at least
\[
\gamma_r\left(1-\cos\frac{2\pi}{n}\right)\geq\delta.
\]
Every other contribution is at most the corresponding $\gamma_r$. Consequently,
\[
\operatorname{Re}(a_iW_1)\leq G-\delta.
\]
We can now choose a bias between these two values. Set
\[
\beta=-G+\frac{\delta}{2}.
\]
Then
\[
\operatorname{Re}(a_iW_1)+\beta=\frac{\delta}{2}>0
\qquad\text{if the motif starts at }i,
\]
and
\[
\operatorname{Re}(a_iW_1)+\beta\leq-\frac{\delta}{2}<0
\qquad\text{otherwise}.
\]
Recall that in the complex construction
\[
r_i=\operatorname{ReLU}(a_iW_1+\beta)
=\max\bigl(0,\operatorname{Re}(a_iW_1)+\beta\bigr).
\]
Thus
\[
r_i=\frac{\delta}{2}\qquad\text{if the motif starts at }i,
\]
\[
r_i=0\qquad\text{otherwise}.
\]
Finally, choose
\[
W_2=\frac{2}{\delta}e_{2n+1}.
\]
The last coordinate of $a_i$ is zero, so the last coordinate of the output is $1$ at a motif start and $0$ elsewhere:
\[
(\mathbf{H}_1(x))_{i,\,2n+1}=\frac{2}{\delta}r_i=M_m(x)_i.
\]
\begin{flushright}$\square$\end{flushright}

\section{Realization with two real heads}
We now realize the same calculation with real matrices and two attention heads. Recall the sums
\[
t_k(i)=\sum_{\substack{r\in\operatorname{supp}(m)\\x_{i+r}=A_k}}\gamma_r\omega_{m_r},
\qquad k=0,\ldots,n-1.
\]
The first head will collect their real parts, and the second head will collect their imaginary parts. Write
\[
\omega_{A_k}=\cos\theta_k+\mathrm{i}\sin\theta_k,\qquad
\theta_k=\frac{2\pi k}{n},\qquad \rho_r=p_r+\mathrm{i}q_r.
\]
For $r\in\operatorname{supp}(m)$, if $m_r=A_k$, then
\[
p_r=\gamma_r\cos\theta_k,\qquad q_r=\gamma_r\sin\theta_k;
\]
both are zero outside the support. The two score matrices are
\[
S^R_{ij}=p_{j-i},\qquad S^I_{ij}=q_{j-i}.
\]
Choose the real representation dimension $d=3n+1$. The first $n$ coordinates represent the input letters, the next $n$ collect real parts, the next $n$ collect imaginary parts, and the final coordinate holds the answer. As in the complex construction, the input row $h_i$ is $e_{k+1}$ when $x_i=A_k$, now regarded as a vector in $\mathbb R^d$. Thus $\mathbf{H}_0\in\mathbb R^{L\times d}$. The value maps $W_V^R,W_V^I\in\mathbb R^{d\times d}$ satisfy
\[
e_{k+1}W_V^R=e_{n+k+1},\qquad
e_{k+1}W_V^I=e_{2n+k+1},\qquad k=0,\ldots,n-1.
\]
All remaining basis vectors are mapped to zero. With $V^R=\mathbf{H}_0W_V^R$ and $V^I=\mathbf{H}_0W_V^I$, both value matrices lie in $\mathbb R^{L\times d}$, and the head outputs are $S^RV^R$ and $S^IV^I$.

Each head produces an $L\times d$ matrix. We place these matrices side by side:
\[
[S^RV^R\mid S^IV^I]\in\mathbb R^{L\times 2d}.
\]
The vertical line separates the columns of the first head from those of the second; it denotes horizontal concatenation. We choose the output projection
\[
W_O=\begin{pmatrix}I_d\\I_d\end{pmatrix}\in\mathbb R^{2d\times d}.
\]
Multiplication by $W_O$ combines the outputs of the two heads, so the matrix after the residual connection is
\[
\mathbf{A}_1=\mathbf{H}_0+[S^RV^R\mid S^IV^I]W_O
=\mathbf{H}_0+S^RV^R+S^IV^I.
\]
Here $a_i$ denotes row $i$ of this matrix $\mathbf{A}_1\in\mathbb R^{L\times d}$.
At every position the results of the two heads appear in different groups of coordinates. This is because of our choice of the value maps: the first head uses coordinates $n+1,\ldots,2n$, and the second uses coordinates $2n+1,\ldots,3n$. Thus adding the outputs preserves both groups. More explicitly, for $k=0,\ldots,n-1$,
\[
(S^RV^R)_{i,n+k+1}=
\sum_{\substack{0\leq r<L\\x_{i+r}=A_k}}p_r=\operatorname{Re}t_k(i),
\]
\[
(S^IV^I)_{i,2n+k+1}=
\sum_{\substack{0\leq r<L\\x_{i+r}=A_k}}q_r=\operatorname{Im}t_k(i).
\]
Thus the value maps place the two results in separate coordinates, while $W_O$ adds the head outputs.

We choose the column vector
\[
W_1=\sum_{k=0}^{n-1}\left(\cos\theta_k\,e_{n+k+1}^{T}
+\sin\theta_k\,e_{2n+k+1}^{T}\right).
\]
It combines the real and imaginary parts:
\[
a_iW_1=\sum_{k=0}^{n-1}\left(
\cos\theta_k\,\operatorname{Re}t_k(i)
+\sin\theta_k\,\operatorname{Im}t_k(i)\right).
\]
Indeed, since $\overline{\omega_{A_k}}=\cos\theta_k-\mathrm{i}\sin\theta_k$,
\[
\operatorname{Re}\bigl(t_k(i)\overline{\omega_{A_k}}\bigr)
=\cos\theta_k\,\operatorname{Re}t_k(i)
+\sin\theta_k\,\operatorname{Im}t_k(i).
\]
Therefore
\[
a_iW_1=\operatorname{Re}\sum_{k=0}^{n-1}t_k(i)\overline{\omega_{A_k}}.
\]
The residual input contributes nothing because the first $n$ coordinates of $W_1$ are zero.

This is exactly the real quantity used in the complex construction. Recall that
\[
G=\sum_{r\in\operatorname{supp}(m)}\gamma_r,\qquad
\delta=\left(1-\cos\frac{2\pi}{n}\right)
\min_{r\in\operatorname{supp}(m)}\gamma_r>0.
\]
We use the same bias:
\[
\beta=-G+\frac{\delta}{2}.
\]
The ordinary real-valued ReLU gives
\[
r_i=\operatorname{ReLU}(a_iW_1+\beta)=\frac{\delta}{2}
\qquad\text{if the motif starts at }i,
\]
\[
r_i=0\qquad\text{otherwise}.
\]
Choose the row vector
\[
W_2=\frac{2}{\delta}e_{3n+1}.
\]
The last coordinate of $a_i$ is zero. Therefore
\[
(\mathbf{H}_1(x))_{i,\,3n+1}=\frac{2}{\delta}r_i=M_m(x)_i.
\]

The construction above proves the following theorem.

\noindent\textbf{Theorem 2.} \textit{Let $m$ be a motif over an alphabet of $n\geq2$ letters, with at least two prescribed positions. Then it is possible to construct a simplified Transformer with one block, two real-valued attention heads, and embedding dimension $d=3n+1$, such that for every cyclic text $x$ of length $L$ and every position $i$,}
\[
(\mathbf{H}_1(x))_{i,\,3n+1}=M_m(x)_i.
\]
\textit{In this construction, the FFN has width $1$.}

\noindent\textbf{Remark 1.} \textit{The points associated with the letters do not have to be equally spaced on the unit circle. The same construction works for any $n$ distinct points $\omega_{A_0},\ldots,\omega_{A_{n-1}}$ on the unit circle.}

\textit{Indeed, put}
\[
c=\max_{j\ne k}\operatorname{Re}\bigl(\omega_{A_k}\overline{\omega_{A_j}}\bigr).
\]
\textit{Since the points are distinct and the alphabet is finite, $c<1$. If the two letters agree, the corresponding real part is $1$; if they differ, it is at most $c$. Thus we may replace the gap used above by}
\[
\delta=(1-c)\min_{r\in\operatorname{supp}(m)}\gamma_r>0.
\]
\textit{The coefficients of $W_1$ are chosen using the new points. We then choose $\beta=-G+\delta/2$ and use the corresponding coefficient $2/\delta$ in $W_2$. The proof works in the same way.}

\textit{Equally spaced points have the advantage that $c=\cos(2\pi/n)$, giving an explicit formula for the gap.}

More generally, the points on the unit circle may be replaced by distinct unit vectors $v_0,\ldots,v_{n-1}$ in $\mathbb R^p$. Their inner products have the same property: $\langle v_k,v_k\rangle=1$, while $\langle v_k,v_j\rangle<1$ for $k\ne j$. The construction can then be extended by using one real-valued head for each coordinate of these vectors. This gives a construction with $p$ heads and embedding dimension $d=n+pn+1$.

\noindent\textbf{Remark 2.} Let $M$ motifs over the same alphabet be given. We assign a pair of attention heads to each motif; each pair constructs one positional map. The first $n$ coordinates, which represent the letters of the text, are shared by all motifs. For each motif, the construction uses two groups of $n$ coordinates for the real and imaginary parts and one coordinate for its output map. Thus $2M$ heads, representation dimension
\[
d=n+M(2n+1),
\]
and FFN width $M$ are sufficient. Each head produces an $L\times d$ matrix. The output projection $W_O\in\mathbb R^{2Md\times d}$ combines the concatenated head outputs, placing the results for different motifs in their respective groups of coordinates. The FFN uses one hidden unit for each motif. These dimensions are sufficient for this construction.

\noindent\textbf{Remark 3.} In the real-valued construction for one motif, the dimension of the embedding space is $3n+1$, where $n$ is the number of letters in the alphabet. This dimension may become large when the alphabet is large, for example when its letters represent tokens.

On the other hand, when we study a short text, we may restrict attention to a smaller alphabet containing the letters that occur in the text and in the motif. The construction can then be applied to that smaller alphabet.

\section{An example}
Let the alphabet be $\{A,B,C\}$, let $x=ABCB$, and let the motif be $m=BC$. Thus $L=4$, $n=3$, and the real representation dimension is $10$. The motif starts only at position $1$, so its positional map is $(0,1,0,0)$.

The letters A, B, and C correspond to three equally spaced points on the unit circle. Their angles are
\[
\theta_A=0,\qquad \theta_B=\frac{2\pi}{3},\qquad \theta_C=\frac{4\pi}{3}.
\]
Thus
\[
\omega_A=e^{\mathrm{i}\theta_A},\qquad
\omega_B=e^{\mathrm{i}\theta_B},\qquad
\omega_C=e^{\mathrm{i}\theta_C}.
\]
The motif is $BC$. We choose
\[
\gamma_0=\gamma_1=1,\qquad \gamma_2=\gamma_3=0.
\]
Therefore its positional coefficients are
\[
\rho_0=\omega_B=e^{\mathrm{i}\theta_B},\qquad
\rho_1=\omega_C=e^{\mathrm{i}\theta_C},\qquad
\rho_2=\rho_3=0.
\]
Writing $\rho_r=p_r+\mathrm{i}q_r$, we obtain
\[
p_0=\cos\theta_B,\qquad q_0=\sin\theta_B,
\]
\[
p_1=\cos\theta_C,\qquad q_1=\sin\theta_C,
\]
and $p_2=p_3=q_2=q_3=0$. For the numerical calculations below, put $s=\sqrt3/2$. Then
\[
p=(-\tfrac12,-\tfrac12,0,0),\qquad q=(s,-s,0,0).
\]

The input matrix is
\[
\mathbf{H}_0=\begin{pmatrix}e_1\\e_2\\e_3\\e_2\end{pmatrix}.
\]
The first value map sends the vectors representing A, B, and C to $e_4,e_5,e_6$, respectively:
\[
e_1W_V^R=e_4,\qquad e_2W_V^R=e_5,\qquad e_3W_V^R=e_6.
\]
The second value map sends them to $e_7,e_8,e_9$:
\[
e_1W_V^I=e_7,\qquad e_2W_V^I=e_8,\qquad e_3W_V^I=e_9.
\]
Both value maps send the remaining basis vectors to zero. Therefore the value matrices are
\[
V^R=\mathbf{H}_0W_V^R=\begin{pmatrix}e_4\\e_5\\e_6\\e_5\end{pmatrix},\qquad
V^I=\mathbf{H}_0W_V^I=\begin{pmatrix}e_7\\e_8\\e_9\\e_8\end{pmatrix}.
\]
We denote row $i$ of $V^R$ by $v_i^R$ and row $i$ of $V^I$ by $v_i^I$. Since $p_2=p_3=q_2=q_3=0$, the two head outputs at position $i$ are
\[
(S^RV^R)_i=\cos\theta_B\,v_i^R+\cos\theta_C\,v_{i+1}^R,
\]
\[
(S^IV^I)_i=\sin\theta_B\,v_i^I+\sin\theta_C\,v_{i+1}^I.
\]
The first head gives the following values in coordinates 4--6, corresponding to A, B, and C:
\[
\begin{array}{c|ccc}
 i&4\;(A)&5\;(B)&6\;(C)\\\hline
 0&\cos\theta_B&\cos\theta_C&0\\
 1&0&\cos\theta_B&\cos\theta_C\\
 2&0&\cos\theta_C&\cos\theta_B\\
 3&\cos\theta_C&\cos\theta_B&0
\end{array}
\]
The second head gives the following values in coordinates 7--9:
\[
\begin{array}{c|ccc}
 i&7\;(A)&8\;(B)&9\;(C)\\\hline
 0&\sin\theta_B&\sin\theta_C&0\\
 1&0&\sin\theta_B&\sin\theta_C\\
 2&0&\sin\theta_C&\sin\theta_B\\
 3&\sin\theta_C&\sin\theta_B&0
\end{array}
\]
For example, at position 0 the text letters are $x_0=A$ and $x_1=B$. The first head places $\cos\theta_B$ in coordinate 4 and $\cos\theta_C$ in coordinate 5. The second does the same with the corresponding sines. At position 3 the next position is 0, by cyclicity.

These two tables give respectively the real and imaginary parts of the complex sums $t_A(i),t_B(i),t_C(i)$. For example, $t_A(0)=\rho_0=\omega_B$ and $t_B(0)=\rho_1=\omega_C$. The projection $W_O=\binom{I_{10}}{I_{10}}$ adds the two head outputs, retaining their real and imaginary parts in coordinates 4--6 and 7--9, respectively.

We choose
\[
W_1=\left(0,0,0,\;\cos\theta_A,\cos\theta_B,\cos\theta_C,\;\sin\theta_A,\sin\theta_B,\sin\theta_C,\;0\right)^T.
\]
The first three entries are zero, so the input row $h_i$ makes no contribution to $a_iW_1$. Using the two tables above, we obtain
\[
\begin{aligned}
a_0W_1&=\cos\theta_B\cos\theta_A+\sin\theta_B\sin\theta_A\\
&\quad+\cos\theta_C\cos\theta_B+\sin\theta_C\sin\theta_B=-1,\\[4pt]
a_1W_1&=\cos^2\theta_B+\sin^2\theta_B+\cos^2\theta_C+\sin^2\theta_C=2,\\[4pt]
a_2W_1&=\cos\theta_C\cos\theta_B+\sin\theta_C\sin\theta_B\\
&\quad+\cos\theta_B\cos\theta_C+\sin\theta_B\sin\theta_C=-1,\\[4pt]
a_3W_1&=\cos\theta_C\cos\theta_A+\sin\theta_C\sin\theta_A\\
&\quad+\cos^2\theta_B+\sin^2\theta_B=\tfrac12.
\end{aligned}
\]
Here we use the identity
\[
\cos\alpha\cos\beta+\sin\alpha\sin\beta=\cos(\alpha-\beta).
\]

In the general construction,
\[
G=\gamma_0+\gamma_1=2.
\]
Since $n=3$ and $\gamma_0=\gamma_1=1$,
\[
\delta=\left(1-\cos\frac{2\pi}{3}\right)\min(\gamma_0,\gamma_1)=\frac32.
\]
Therefore we choose
\[
\beta=-G+\frac{\delta}{2}=-2+\frac34=-\frac54.
\]
The inputs to ReLU at the four positions are
\[
\begin{aligned}
a_0W_1+\beta&=-1-\tfrac54=-\tfrac94,\\
a_1W_1+\beta&=2-\tfrac54=\tfrac34,\\
a_2W_1+\beta&=-1-\tfrac54=-\tfrac94,\\
a_3W_1+\beta&=\tfrac12-\tfrac54=-\tfrac34.
\end{aligned}
\]
Recall that $r_i$ is the output of ReLU at position $i$:
\[
r_i=\operatorname{ReLU}(a_iW_1+\beta).
\]
Hence
\[
(r_0,r_1,r_2,r_3)=(0,\tfrac34,0,0).
\]
Finally, choose the row vector
\[
W_2=\frac43e_{10}=\left(0,0,0,0,0,0,0,0,0,\frac43\right).
\]
It maps the scalar $r_i$ to a row vector whose only possibly nonzero coordinate is the tenth:
\[
r_iW_2=\left(0,0,0,0,0,0,0,0,0,\frac43r_i\right).
\]
The tenth coordinate of $a_i$ is zero. Therefore the tenth column of $\mathbf{H}_1(x)$ is
\[
(\mathbf{H}_1(x))_{\cdot,10}=(0,1,0,0)^T.
\]
This is exactly the positional map of the motif $BC$ in the text $ABCB$.

\section{Further questions}
In practical applications there may be very many relevant motifs. This raises the question of how a Transformer can represent and combine them efficiently, and how its computations remain stable. The present construction isolates positional attention and the feed-forward network; the roles of content-dependent attention, additional blocks, softmax, and normalization remain questions for further study.
\section*{Acknowledgements}
The author thanks Robert Forchheimer and Eric Setterqvist for useful discussions.

The author gratefully acknowledges ChatGPT (OpenAI, GPT-6.1 Terra Medium) for the joint work on this paper. Through a sustained dialogue, we developed the construction and its interpretation and prepared the presentation and the text.

\section*{References}
\noindent [1] N. Kruglyak. \textit{A Laboratory Model for Studying a Simplified Transformer}.\\
\href{https://arxiv.org/abs/2612.25429}{arXiv:2612.25429}, 2026.
\end{document}